\documentclass[conference]{IEEEtran}
\IEEEoverridecommandlockouts
\usepackage{cite}
\usepackage{amsmath,amssymb,amsfonts}
\usepackage{float}
\usepackage{placeins}
\usepackage{algorithm}
\usepackage{algpseudocode}
\usepackage{graphicx}
\usepackage{textcomp}
\usepackage{xcolor}
\usepackage[hidelinks]{hyperref}

\usepackage{tfrupee}

\def\BibTeX{{\rm B\kern-.05em{\sc i\kern-.025em b}\kern-.08em
    T\kern-.1667em\lower.7ex\hbox{E}\kern-.125emX}}

\begin{document}

\title{TravelPlanner: Intelligent Multimodal Route Optimization and LLM-Driven Personalized Itinerary Generation}

\author{

\IEEEauthorblockN{
Sundaram,
Sambhav Mishra,
Aggimalla Abhishek,
Nenavath Likhith Naik,
Snehalatha S H,
Animesh Chaturvedi
}

\IEEEauthorblockA{
Indian Institute of Information Technology Dharwad\\
Karnataka, India
}

}


\maketitle

\begin{abstract}
Travel planning requires coordinating multiple heterogeneous services, often leading to fragmented user experiences. We present \textit{TravelPlanner}, a cloud-based full-stack system that integrates large language models (LLMs) with real-time data services to generate personalized, end-to-end travel itineraries. The system combines (i) Gemini-based itinerary generation, (ii) a schedule-aware multimodal route optimization module using A* search, and (iii) cloud-native data services for scalable personalization via user historical data. Unlike traditional recommenders, TravelPlanner produces coherent day-by-day plans directly from natural language inputs while respecting constraints such as budget, duration, and transport availability. The comparative route analysis demonstrates fastest, cheapest, and balanced routes with respect to travel time and overall cost.
\end{abstract}

\section{Introduction}

Modern travel planning is often a complex and time-consuming endeavor. Travelers frequently find themselves switching between multiple platforms to book flights, secure accommodations, explore local attractions, and stay updated on weather conditions. This constant toggling disrupts the planning flow and can make the experience overwhelming. Coordinating group trips adds another layer of complexity, as aligning everyone’s preferences, budgets, and schedules can quickly become a logistical challenge. Cloud Data Services \cite{narasayya2022multi} will be helpful in creating real-time services like Google Maps and Gemini.

Historically, legacy travel platforms have relied on static recommendations and fragmented experiences, forcing users into a time-consuming process of cross-referencing review sites and switching between multiple platforms to manually resolve multi-objective conflicts and logistical challenges. However, the rise of advanced technologies—particularly large language models (LLMs) — offers the opportunity to create travel solutions that are personalized, adaptive, and dynamic. Rather than treating trip planning as a simple checklist, modern systems can understand user intentions, adjust in real-time and streamline the planning process.

Recent advances in LLMs have shown remarkable potential for automating aspects of travel planning. Yet, even state-of-the-art models encounter challenges when faced with the multifaceted constraints of real-world trips, which often require balancing hard and soft constraints simultaneously. AI-driven travel planning has evolved from traditional recommendation systems to modern generative agents. While early approaches used collaborative and content-based filtering based on popularity or location, our system employs a generative LLM to produce complete itineraries from natural language prompts rather than retrieving items from a fixed database.

An interactive Gemini LLM chat support system offers real-time assistance, powered by large language models, similar to approaches explored in effective virtual agents \cite{hasan2023sapien}, user personalized itineraries views \cite{pati2025evaluating}, and LLM-based planning systems \cite{ahmed2025quality}. 

Our system, TravelPlanner, addresses these challenges by consolidating all aspects of trip planning into a single, intelligent platform. The system is a modular full-stack design that ensures high performance and provides scalability, positioning TravelPlanner as a practical, end-to-end solution in the evolving landscape of AI and Data Services driven travel. Key functionalities include LLM-powered itinerary generation where Gemini creates contextual plans based on user inputs and historical data recommendations.

\textbf{Contributions.} The key contributions of this work are:

\begin{itemize}
    \item We design a cloud-based, full-stack travel planning system integrating LLMs with real-time data services.
    \item We propose a multimodal, schedule-aware route optimization algorithm based on A* search for realistic transport planning.
    \item We introduce a unified data service architecture leveraging Firestore for scalable and flexible itinerary storage.
    \item We provide a deployed, end-to-end system with real-world usability.
\end{itemize}

\section{TravelPlanner Data Services System}

\begin{figure}[t]
  \centering
  \includegraphics[width=0.48\textwidth]{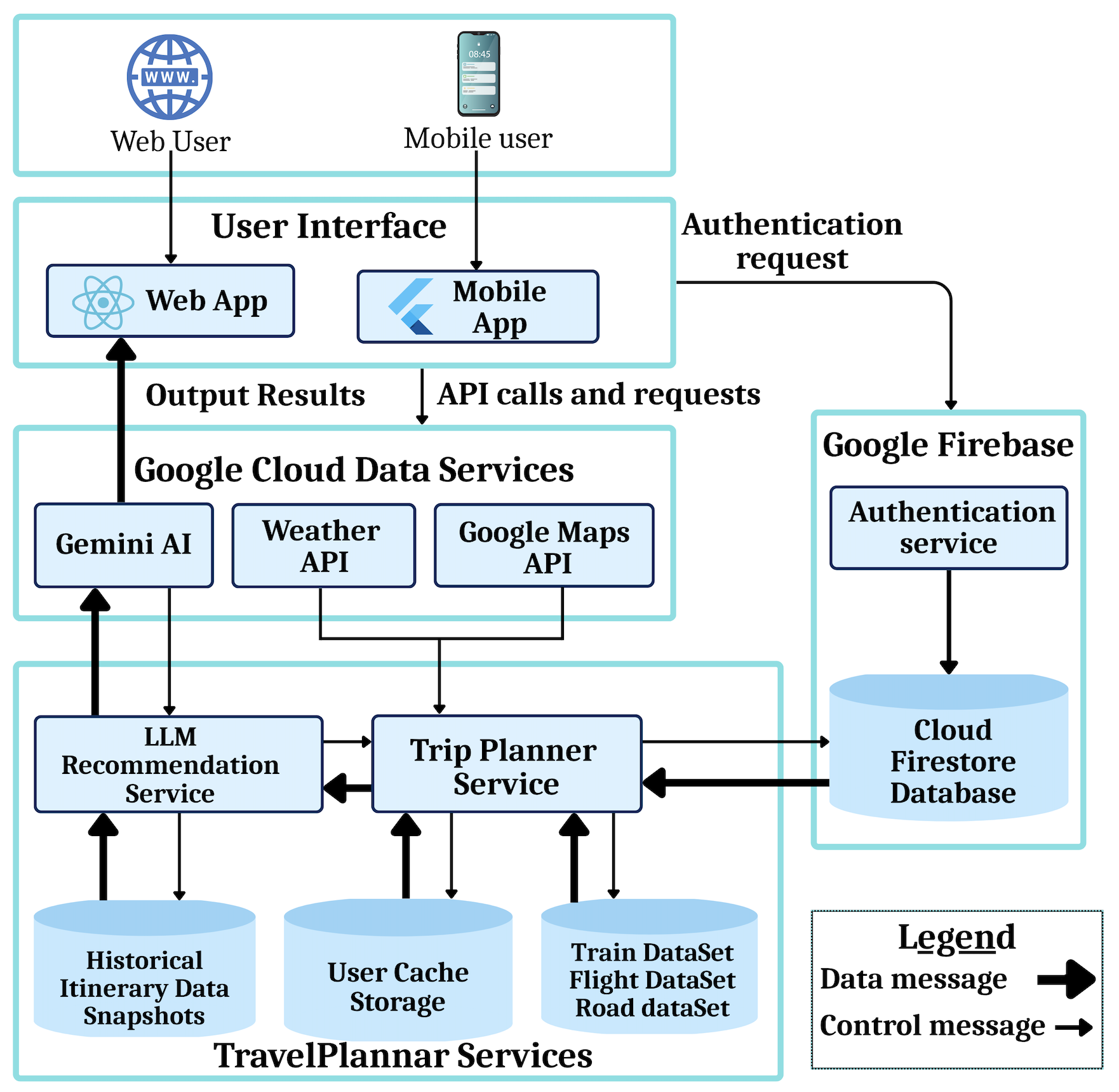}
  \caption{System Architecture of the TravelPlanner, with data flow between the frontend, backend, and cloud data services.}
  \label{fig:detailed_architecture}
\end{figure}

TravelPlanner in Figure \ref{fig:detailed_architecture} leverages Google’s Gemini LLM, a powerful general-purpose language model, as the engine for both reasoning and content generation. This allows the system to produce complete, descriptive itineraries—including tips, recommendations, and packing lists—based on natural language user inputs. The backend, developed using Node.js, orchestrates communication between microservices and external APIs, including real-time weather updates and mapping data. The frontend, built with React and the Next.js framework, delivers a responsive, interactive, and collaborative user experience. The platform’s core is its ability to translate simple user inputs into a rich, detailed travel plan. Users begin by specifying their destination, trip duration, budget, and travel style using an intuitive form. The system then processes these preferences to generate a complete travel solution, leveraging advanced reasoning capabilities.

The platform also features end-to-end booking integration, seamlessly connecting with APIs for arranging flights, trains, and local activities. To ensure relevance, the system provides dynamic itinerary updates by using real-time weather and traffic data to suggest on-the-fly adjustments. Finally, an interactive Gemini LLM chat support system offers real-time assistance, answering user questions and providing instant support through conversational agents powered by large language models.

The application is built on a modern, decoupled client-server model designed for scalability and maintainability, consisting of three primary layers: the Frontend, the Backend Server, and Cloud Data Services. This separation of concerns allows each part of the system to handle its specific tasks efficiently, following best practices in web application architecture.

\subsection{Frontend: Web and Mobile}
\begin{figure*}[h]
  \centering
  \includegraphics[width=1.0\textwidth]{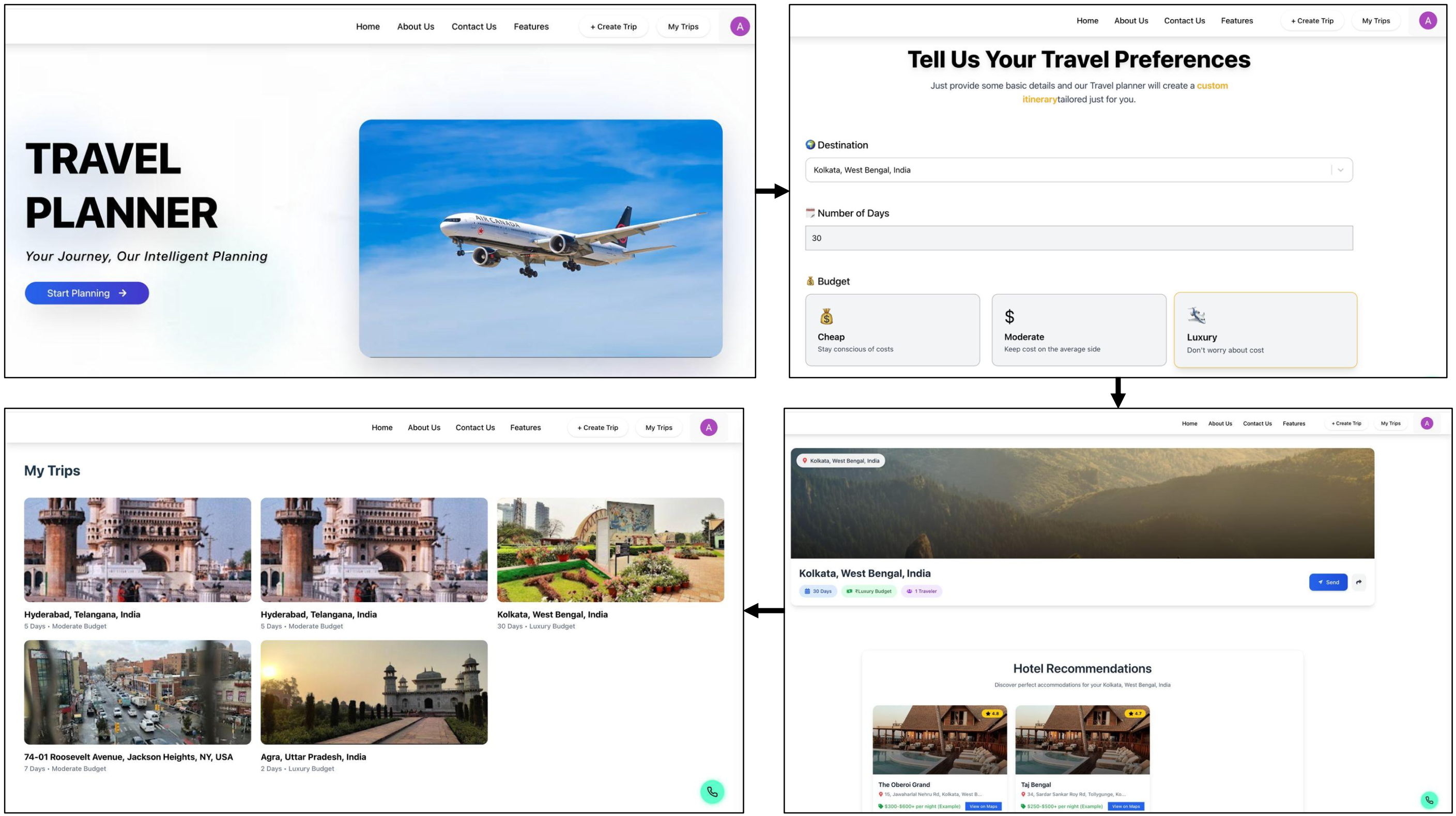}
  \caption{TravelPlanner App – User Journey Flow}
  \label{fig:web}
\end{figure*}

\begin{figure}[h]
  \centering
  \includegraphics[width=0.5\textwidth]{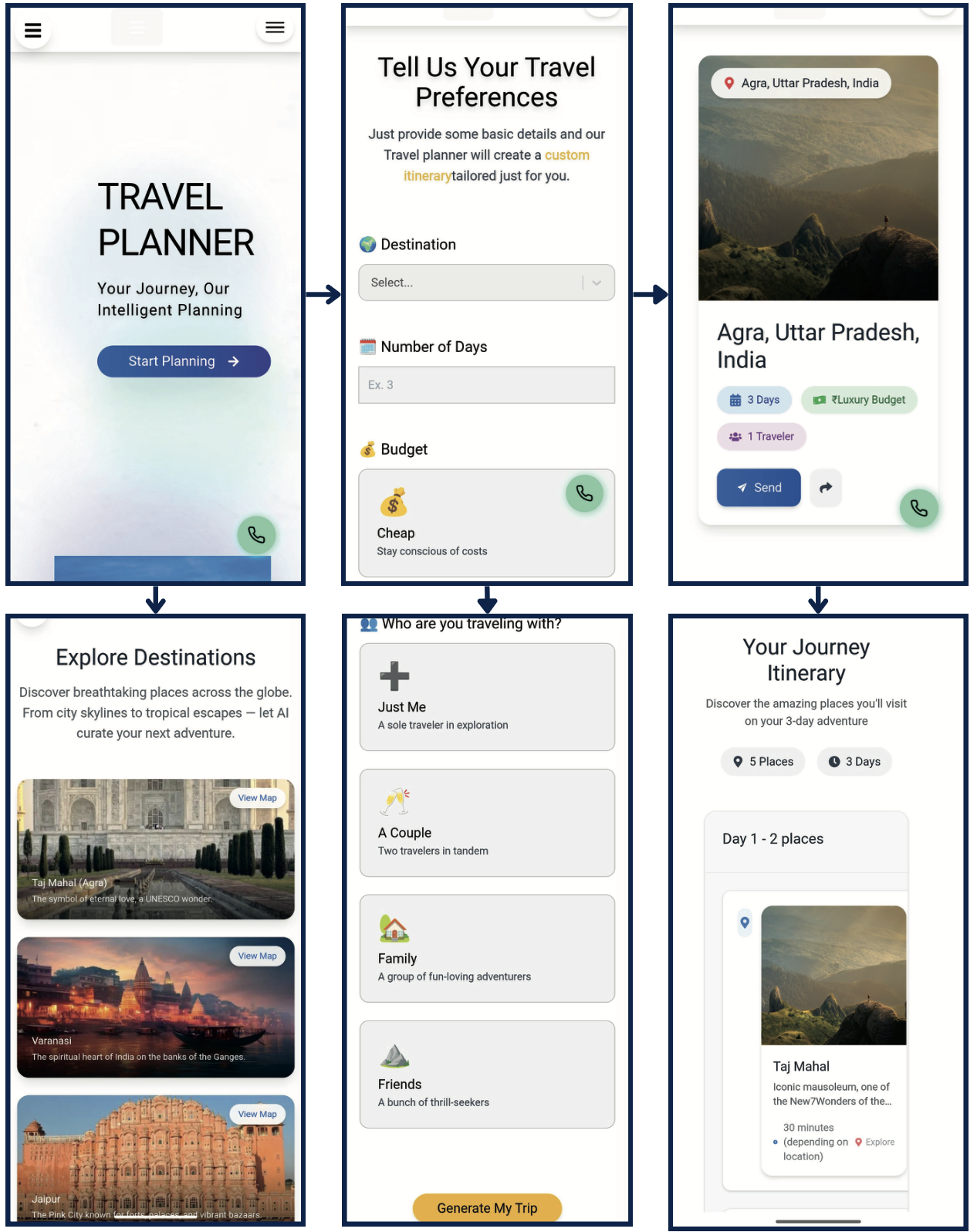}
  \caption{TravelPlanner App – User Journey Flow.}
  \label{fig:label}
\end{figure}

We have implemented the frontend as the user-facing component of the application using React and the Next.js framework for the web, hosted on Vercel. We have designed it to provide a fast, responsive, and interactive interface where travelers can input trip details, explore destinations, and view personalized itineraries. We have included dynamic forms, interactive dashboards, and intuitive navigation to ensure a seamless user experience. User authentication is managed directly via Firebase Auth, enabling secure login and sign-up flows. Figure \ref{fig:web} shows the web interface, while Figure \ref{fig:label} illustrates the mobile interface.

\subsection{Backend: Google Cloud Data Services}
In our project, we implemented the backend as a Node.js–based RESTful API, serving as the central orchestration layer to efficiently manage multiple frontend requests. All incoming requests first pass through our API Router, where our Input Validation module verifies that the data is complete and correct. After validation, user preferences are handled by our AI Processing module, which constructs structured prompts and sends them to the Gemini AI API for personalized itinerary generation. Gemini provides contextual reasoning, natural language interaction, and adaptive recommendations, enabling our system to go beyond conventional rule-based travel planning.

\textbf{External APIs:} We integrated Google Maps and Weather APIs to enhance the itineraries with accurate location and real-time weather information. Persistent data operations are managed through our Database Connector, which handles reading from and writing to Firebase Cloud Firestore. The Weather Handler retrieves real-time updates, and Firebase Authentication ensures secure user identity management while correctly linking user data.

In our implementation, the backend follows a streamlined end-to-end workflow: frontend requests are validated, enriched with historical and real-time data, processed by the AI module, stored in Firestore, and returned to the frontend for visualization. This modular approach ensures scalability, security, and fast response times, providing a smooth and interactive travel planning experience.

\textbf{Design Rationale:} Firebase Cloud (Firestore) was selected over traditional relational databases due to its schema flexibility, native cloud scalability, and tight integration with Firebase Authentication. The document-oriented data model aligns well with the semi-structured nature of travel itineraries, which may vary across users and trips. This choice reduces schema evolution overhead and simplifies data management in a rapidly evolving application environment.

\subsection{TravelPlanner Services}
We developed TravelPlanner Services, which is organized around key entities for effective application data management, inspired by existing tourism recommendation systems. 

\textbf{User Historical Data} is an entity that stores core user information, including a unique user ID, name, and email. Destinations catalog travel locations using a destination ID, name, and country. Itineraries are uniquely identified and linked to users and destinations, with itinerary details stored in a flexible JSON format. Hotels maintain information such as name, location, price, and rating, while Bookings associate users with hotels through a booking ID and corresponding check-in and check-out dates.

\textbf{User Historical Data Consistency:} All trip documents include system-generated timestamps (createdAt, updatedAt) to maintain temporal consistency and enable user historical data tracking of itinerary updates. This facilitates rollback, auditing, and synchronization across user sessions.

\textbf{User Query Access Patterns:} The system primarily performs scoped queries within a user’s trips sub-collection, eliminating the need for expensive cross-collection joins. This access pattern ensures predictable query performance and aligns with Firestore’s hierarchical data retrieval model.

\textbf{Security Enforcement Strategy:} Firestore Security Rules enforce strict UID-based access control, ensuring that users can only read or modify documents associated with their authenticated identity. This server-side enforcement prevents unauthorized access even in the presence of compromised client applications.

\subsection{Multimodal Route Optimization}

The experimental dataset comprises three transportation layers: railway, roadway, and airway networks. Each record contains the source city, destination city, travel duration, departure time, cost, and availability status. While railway and roadway layers provide dense connectivity, the airway layer is comparatively sparse due to limited availability of flights. This heterogeneity makes the dataset suitable for evaluating multimodal route planning under realistic constraints.

During preprocessing, unavailable routes and inconsistent entries were removed or normalized to ensure a uniform representation across all transport modes. For roadway connections, distances were converted into travel durations using an average speed assumption, enabling seamless integration with rail and air data. The resulting unified dataset is modeled as a directed graph \( G = (V, E) \), where \( V \) represents cities and \( E \) denotes transport connections. Each edge \( e \in E \) is associated with attributes: transport mode \( m \), duration \( \delta \), cost \( \gamma \), and departure time \( \tau \).

Algorithm~\ref{alg:multimodal_astar} summarizes the proposed schedule-aware multimodal A* search procedure. Unlike conventional A* search terminates upon reaching the destination once, whereas our approach incorporates schedule constraints directly into the route-search procedure, multimodal transport, and multi-objective ranking. The proposed approach distinguishes from traditional shortest-path algorithms and makes it well-suited for real-world travel planning applications.

\begin{algorithm}[]
\caption{Schedule-Aware Multimodal A* Route Search}
\label{alg:multimodal_astar}
\begin{algorithmic}[1]

\Require Graph $G=(V,E)$, source $s$, destination $d$
\Ensure Set of feasible routes with total time and cost

\State Initialize priority queue:
\[
PQ \gets \{(f=0,\ g=0,\ c=0,\ v=s,\ t=\bot,\ P=[s],\ D=[],\ day=1)\}
\]
\State Initialize result set $\mathcal{R} \gets \emptyset$

\While{$PQ \neq \emptyset$}
    \State Extract state $(f, g, c, v, t, P, D, day)$ with minimum $f$

    \If{$v = d$}
        \State $\mathcal{R} \gets \mathcal{R} \cup \{(P, g, c, D)\}$
        \State \textbf{continue}
    \EndIf

    \For{each edge $(v \rightarrow u) \in E$}
        \If{$u \in P$} \textbf{continue} \EndIf

        \State Extract edge attributes $(m, \delta, \tau, \gamma)$
        
        \Comment{mode, duration, departure, cost}

        \State $isFirst \gets (t = \bot)$

        \If{$m \in \{\text{train}, \text{flight}\}$}
            \If{$\tau = \bot$} \textbf{continue} \EndIf

            \If{$isFirst$}
                \State $dep \gets \tau$, \quad $wait \gets 0$, \quad $day' \gets 1$
            \Else
                \State $dep \gets \tau$, \quad $shift \gets 0$
                \While{$dep < t$}
                    \State $dep \gets dep + 1440$
                    \State $shift \gets shift + 1$
                \EndWhile
                \State $wait \gets dep - t$
                \State $day' \gets day + shift$
            \EndIf

        \Else
            
            \Comment{Bus / continuous mode}
            \State $dep \gets (540 \text{ if } isFirst \text{ else } t)$
            \State $wait \gets 0$, \quad $day' \gets day$
        \EndIf

        \State $arr \gets dep + \delta$
        \State $g' \gets g + wait + \delta$
        \State $c' \gets c + \gamma$
        \State $t' \gets arr$

        \State $day'' \gets day' + \left\lfloor \frac{arr}{1440} \right\rfloor$

        \State Append step to $D$:
        \[
        (v,u,m,day',day'',dep,arr,wait,\gamma)
        \]

        \State Compute heuristic $h(u)$

        \State Insert into $PQ$:
        \[
        (g' + h(u),\ g',\ c',\ u,\ t',\ P \cup \{u\},\ D,\ day'')
        \]
    \EndFor
\EndWhile
\State Rank $\mathcal{R}$ into \textit{fastest}, \textit{cheapest}, and \textit{balanced}
\State \Return top-$k$ routes
\end{algorithmic}
\end{algorithm}

Given a route \( P \) consisting of \( n \) legs, the total travel time is defined as:
\[
T(P) = \sum_{i=1}^{n} (w_i + \delta_i),
\]
where \( w_i \) denotes the waiting time before leg \( i \), and \( \delta_i \) denotes the travel duration. The total travel cost is computed as:
\[
C(P) = \sum_{i=1}^{n} \gamma_i.
\]
These formulations allow the system to evaluate routes based on both temporal efficiency and economic cost.

To compute feasible routes, we employ a schedule-aware variant of the A* search. Each search state is represented as a tuple: 
\[(f, g, c, v, t, P, D, day),\]
where \( v \) is the current node, \( g \) is the accumulated travel time, \( c \) is the total cost, \( t \) is the current arrival time, \( P \) is the path, \( D \) stores segment-level details, and \( day \) tracks multi-day transitions. The evaluation function is defined as:
\[f(n) = g(n) + h(n),\]
where \( g(n) \) represents the accumulated travel time and \( h(n) \) is a heuristic estimate of the remaining travel time. In our implementation, \( h(n) \) is chosen as the minimum observed edge duration in the network, ensuring admissibility with computational simplicity. 

The heuristic uses the minimum observed edge duration as a lower bound on the remaining travel time. Since this value does not assume a faster-than-observed transition, it provides an optimistic estimate of the remaining travel cost under the adopted edge-cost representation.

In terms of computational complexity, the routing procedure follows the standard priority-queue implementation of A*. For a graph with \(|V|\) vertices and \(|E|\) edges, the conventional worst-case bound with a binary heap is \(O((|V|+|E|)\log |V|)\), subject to the adopted state representation and edge-relaxation procedure. The inclusion of schedule information does not change the basic priority-queue structure; however, temporal state handling may increase the number of feasible state transitions considered during search. The practical execution time therefore depends on the number of multimodal connections, scheduled departures, and reachable temporal states. The algorithm requires storage for the graph representation, temporal/schedule information, and the priority queue. Accordingly, the memory requirement is dependent on both the underlying graph size and the number of temporal states represented during routing.

A distinguishing feature of the proposed approach is its handling of time-dependent edge constraints. For scheduled modes such as trains and flights, departures are fixed; thus, if a traveler arrives after the scheduled departure time, the algorithm advances to the next available departure by incrementing time in multiples of 1440 minutes (one day). The corresponding waiting time is incorporated into the total travel time. In contrast, roadway transport is modeled as a continuous mode, where buses are assumed to depart immediately upon arrival (or at a fixed start time for the first leg), resulting in zero waiting time.

TravelPlanner enables users to select routes based on their individual preferences, thereby improving decision-making in real-world travel scenarios. Our approach explores the feasible routes by enumerating multiple feasible routes, which enables multi-objective analysis over the generated solution set. After route generation, the resulting set is ranked according to travel time and cost. The top-\(k\) routes are categorized as \textit{fastest}, \textit{cheapest}, or \textit{balanced}. The balanced route represents a trade-off between time and cost.

\subsection{Mathematical Example of Route Evaluation}

The proposed routing procedure is related to established time-dependent and time-expanded shortest-path formulations.  To illustrate the working of the multimodal route optimization module, consider a sample journey from city $A$ to city $D$. Multiple alternative routes exist across different transport modes.

\textbf{Route 1: Multi-leg (Flight + Train + Bus)}

$\bullet$ $A \rightarrow B$ (Flight): duration = 2 hours, cost = \rupee\ 4000

$\bullet$ $B \rightarrow C$ (Train): duration = 5 hours, cost = \rupee\ 1500, wait = 1 hour

$\bullet$ $C \rightarrow D$ (Bus): duration = 6 hours, cost = \rupee\ 800
\[T(P_1) = (0 + 2) + (1 + 5) + (0 + 6) = 14 \text{ hours}\],
\[C(P_1) = 4000 + 1500 + 800 = 6300 \text{ (\rupee)}\]

\textbf{Route 2: Direct Flight}

$\bullet$ $A \rightarrow D$ (Flight): duration = 6 hours, cost = \rupee\ 6900
\[T(P_2) = 6 \text{ hours}, \quad C(P_2) = 6900 \text{ (\rupee)}\]

\textbf{Route 3: Semi-direct (Flight + Bus)}

$\bullet$ $A \rightarrow C$ (Flight): duration = 4 hours, cost = \rupee\ 5000

$\bullet$ $C \rightarrow D$ (Bus): duration = 6 hours, cost = \rupee\ 800
\[T(P_3) = (0 + 4) + (0 + 6) = 10 \text{ hours}\],
\[C(P_3) = 5000 + 800 = 5800 \text{ (\rupee)}\]

\textbf{Route 4: Alternative (Train + Train)}

$\bullet$ $A \rightarrow C$ (Train): duration = 8 hours, cost = \rupee\ 1200

$\bullet$ $C \rightarrow D$ (Train): duration = 7 hours, cost = \rupee\ 1000, wait = 1 hour
\[T(P_4) = (0 + 8) + (1 + 7) = 16 \text{ hours}\], 
\[C(P_4) = 1200 + 1000  = 2200 \text{ (\rupee)}\]

\textbf{Comparative route analysis:} First, \textbf{fastest} is $P_2$ (direct flight, 6 hours). Second, \textbf{cheapest} is $P_4$ (train-based route, \rupee\ 2200). Third, \textbf{balanced} is $P_3$ (moderate time 10 hours and lower cost \rupee\ 5800).

\textbf{Discussion:} This example highlights the multi-objective nature of travel planning. While $P_2$ minimizes travel time, it incurs higher cost. In contrast, $P_4$ significantly reduces cost but increases total travel time. Route $P_3$ provides a practical compromise between time and cost, making it a balanced alternative. Such trade-offs demonstrate the importance of generating multiple feasible routes rather than a single optimal path.

\begin{figure}[h]
  \centering
  \includegraphics[width=0.48\textwidth]{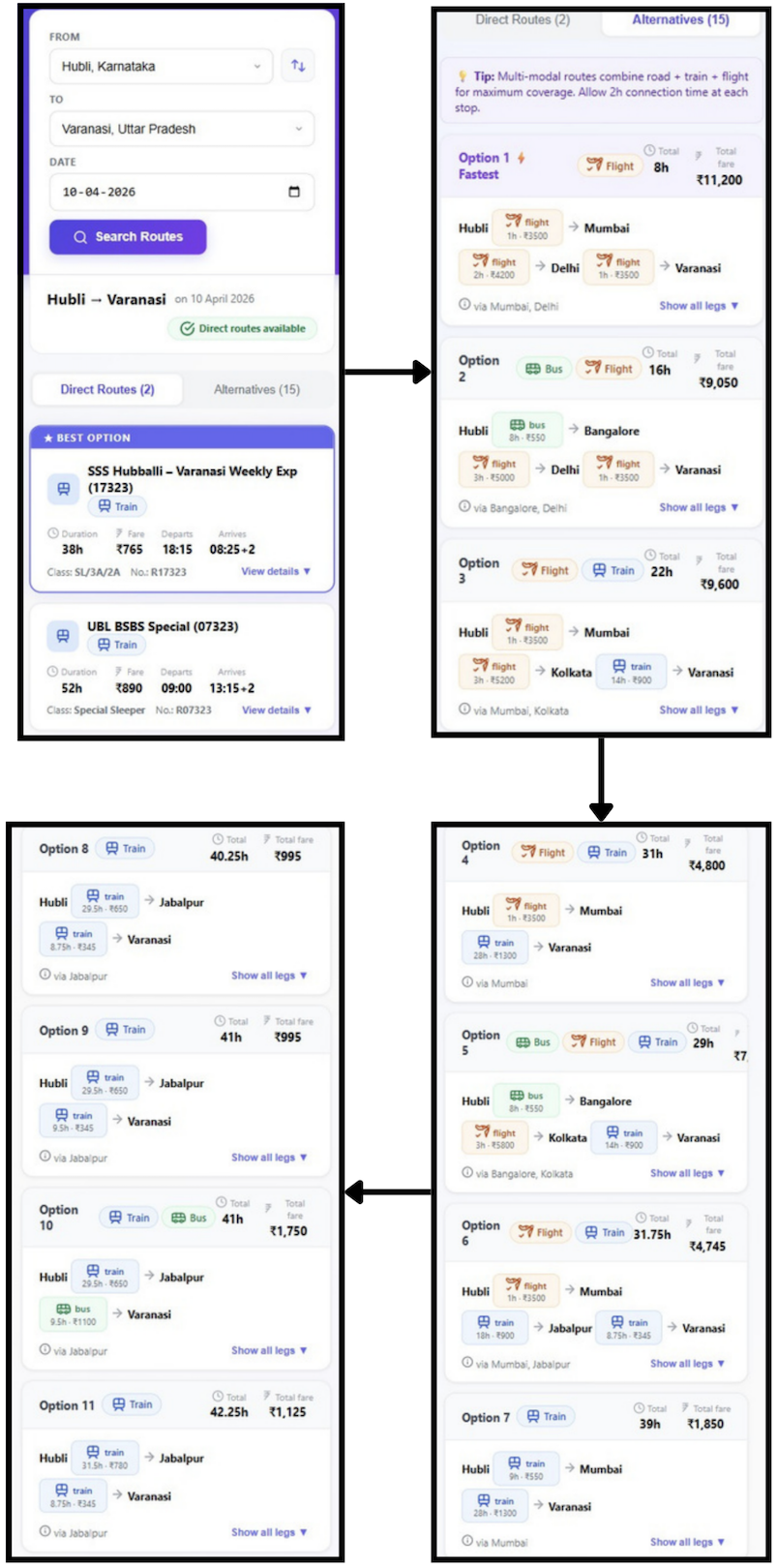}
  \caption{Proposed multimodal architecture for integrated route planning across transport layers.}
  \label{fig:multimodal_architecture}
\end{figure}

\section{Testing and Evaluation}
We conducted systematic testing to evaluate the robustness and performance of the TravelPlanner system. Load testing was performed using the Firebase Emulator Suite by simulating a high number of concurrent users. The baseline system (\textit{Before}) corresponds to the initial implementation without optimizations, while the optimized system (\textit{After}) applies Firestore query indexing, API-level response caching, and improved backend request handling. These changes significantly reduced response latency, improved database query performance, and enhanced scalability, as shown in Table \ref{tab:performance}. The optimization means improving performance by adding Firestore query indexing, caching API responses, and making backend request handling more efficient.

In addition to performance evaluation, the Gemini-generated itineraries were manually assessed for coherence, accuracy, and relevance to user preferences, following established evaluation practices for LLM-based planning systems. Unlike traditional travel platforms that mainly focus on bookings, TravelPlanner emphasizes end-to-end trip planning, as illustrated in Table \ref{tab:travel_features}. Comparative analysis of our TravelPlanner with the other similar websites Table \ref{tab:travel_features} and travel planning platforms \ref{tab:comparison}.
\begin{table*}[!t]
\caption{Performance Comparison of the System Before and After Optimization by adding Firestore.}
\vspace{-0.3cm}
\label{tab:performance}
\centering
\resizebox{\textwidth}{!}{
\begin{tabular}{|p{0.13\textwidth}|p{0.38\textwidth}|c|c|c|}
\hline
\textbf{Metric} & \textbf{Description} & \textbf{Before} & \textbf{After} & \textbf{Improvement} \\
\hline
\textbf{API Response (ms)} & Time taken by the server to reply to a user request. & 850 & 220 & 74\% \\
\hline
\textbf{DB Query (ms)} & Time required to fetch data from the database. & 420 & 95 & 77\% \\
\hline
\textbf{Concurrent Users} & Number of users the system can handle at the same time. & 50 & 250 & 400\% \\
\hline
\textbf{Memory (MB)} & Amount of RAM used by the system during execution. & 45 & 28 & 38\% \\
\hline
\end{tabular}
}
\vspace{-0.2cm}
\end{table*}

\begin{table*}[!t]
\caption{Comparison of Travel Planning Use-cases and Services.}
\vspace{-0.3cm}
\label{tab:travel_features}
\centering
\resizebox{\textwidth}{!}{
\begin{tabular}{|p{0.18\textwidth}|p{0.16\textwidth}|c|c|c|c|}
\hline
\textbf{Use-cases / Services} & \textbf{TravelPlanner} & \textbf{MakeMyTrip} & \textbf{Yatra} & \textbf{EaseMyTrip} & \textbf{Expedia} \\
\hline

\textbf{Itinerary Planning} &
\checkmark Personalized itineraries &
-- & -- & - & - \\
\hline

\textbf{Live Weather} &
\checkmark Weather forecasts &
\checkmark Basic & \checkmark Basic & \checkmark Basic & \checkmark Basic \\
\hline

\textbf{Maps \& Navigation} &
\checkmark Custom maps &
-- & -- & - & - \\
\hline

\textbf{Flight \& Hotel Booking} &
\checkmark Partner APIs &
\checkmark Flights + Hotels &
\checkmark Flights + Hotels &
\checkmark Flights + Hotels &
\checkmark Flights + Hotels \\
\hline

\textbf{Cost Prediction} &
\checkmark Budget estimator &
\checkmark Coupons & \checkmark Coupons & \checkmark Coupons & \checkmark Some deals \\
\hline

\textbf{Offline Support} &
\checkmark Itinerary \& maps &
-- & -- & - & - \\
\hline

\textbf{Group Planning} &
\checkmark Friends/family trip &
-- & -- & - & - \\
\hline
\end{tabular}
}
\vspace{-0.2cm}
\end{table*}

\begin{table*}[!t]
\caption{Comparison of TravelPlanner with Existing Platforms}
\vspace{-0.3cm}
\label{tab:comparison}
\centering
\resizebox{\textwidth}{!}{
\begin{tabular}{|p{0.13\textwidth}|p{0.39\textwidth}|c|c|c|c|}
\hline
\textbf{Feature} & \textbf{Description} & \textbf{TravelPlanner} & \textbf{Google Maps} & \textbf{MakeMyTrip} & \textbf{Expedia} \\
\hline

\textbf{Multi-city \newline Optimization} &
Multi-destination optimal route computation in a single query. &
Yes & Limited & No & No \\
\hline

\textbf{Custom Constraints} &
Supports user-defined constraints like minimum cost or time. &
Yes & No & Partial & Partial \\
\hline

\textbf{Dynamic Route \newline Adjustment} &
Adapts routes based on user preference (time vs cost). &
Yes & Limited & No & No \\
\hline
\end{tabular}
}
\vspace{-0.2cm}
\end{table*}

TravelPlanner presents an end-to-end travel-planning system integrating schedule-aware multimodal A* routing, LLM-based itinerary generation, real-time contextual information, and cloud-native services. The routing module adapts established A* search to account for departure schedules, waiting times, multimodal transitions, and day rollover. The system-level integration enables personalized and interactive itinerary planning, while Firebase services, Firestore indexing, and API caching support scalable data management and improved response latency.

The contribution primarily lies in the practical integration and operationalization of these components rather than introducing a fundamentally new shortest-path algorithm. The system demonstrates the potential of combining generative AI with intelligent transportation services to support flexible, conversational, and preference-aware travel planning.

\textbf{Scalability} extensions may incorporate composite indexing, archival storage for historical data, and multi-region replication to support low-latency global access. Overall, the system provides a foundation for future research on LLM-driven personalization, including predictive trip optimization, collaborative planning, and sustainability-aware travel recommendations.

\textbf{Limitations} include reliance on external APIs, a general-purpose LLM without domain-specific fine-tuning, and limited evaluation. Privacy, hallucination, and sustainability concerns are future works. The routing module adapts A* to scheduled multimodal transportation and day rollover, using a simple, inexpensive admissible heuristic for basic search guidance.


\section{Related Work}

Recent advances in intelligent travel planning have increasingly combined recommender systems, route optimization, and large language models (LLMs). Tomas et al. \cite{de2024trip} proposed hybrid systems such as TRIP-PAL, which combine LLM-based preference understanding with automated planning. While effective, this separation can limit tight integration between reasoning and itinerary generation. In contrast, our system embeds a general-purpose LLM directly into a full-stack React/Node.js application, enabling seamless, interactive, end-to-end travel planning. Existing tour planning approaches often prioritize POI popularity and spatial proximity while overlooking user preferences and time constraints. POIBERT \cite{ho2022poibert} addresses this limitation by modeling POIs as words and trips as sentences using a BERT-based framework, achieving strong performance across multiple cities. Wang et al. \cite{wang2023plan} introduced Plan-and-Solve Prompting, which improves structured reasoning in LLMs by separating planning from execution. This paradigm informs our design, enabling effective reasoning over user preferences and constraints in itinerary generation.

Recent studies have also explored conversational and personalized AI assistants for tourism applications. Hasan et al. \cite{hasan2023sapien} demonstrated that conversational virtual agents can improve user engagement and provide adaptive recommendations in dynamic environments. Similarly, Pati et al. \cite{pati2025evaluating} evaluated personalized itinerary generation using LLMs and highlighted the importance of contextual understanding and user-specific customization. Ahmed et al. \cite{ahmed2025quality} further emphasized the role of quality-aware planning systems that combine reasoning with interactive feedback for travel assistance.

Urban mobility optimization relies heavily on large-scale city data and predictive modeling techniques \cite{zheng2014urban,jin2023spatio}. Vehicular crowdsensing provides a dynamic data collection mechanism that enhances route-aware decision systems \cite{agarwal2021understanding}. Efficient storage and retrieval of spatio-temporal travel data requires scalable cloud infrastructure \cite{mansouri2017data}. In addition, multimodal transportation planning has been widely studied for balancing travel time, operational cost, and route feasibility across rail, road, and air transport systems. However, many existing systems focus primarily on shortest-path computation without incorporating user-centric preferences, schedule-awareness, or natural language interaction.

Unlike traditional travel recommendation platforms that mainly provide booking and navigation support, TravelPlanner combines multimodal route optimization, real-time cloud services, and LLM-driven itinerary generation within a unified architecture. This integration allows the system to support contextual reasoning, personalized recommendations, and interactive trip planning in a scalable cloud-native environment.

\section{Conclusion}

TravelPlanner leverages LLMs to simplify the process of travel planning and provide a user-friendly platform. Its modular architecture supports a wide range of use-cases and services while maintaining flexibility for future extensions, such as predictive analytics, augmented reality, and personalized recommendations. By integrating advances in LLMs, tool use, and personalization, the system demonstrates how LLM-driven planning can be made practical and accessible for everyday users. The integration of multimodal route optimization with cloud-based data services further improves the system’s ability to generate realistic, adaptive, and context-aware itineraries. As LLM technology continues to advance, systems of this kind have the potential to support travelers with greater confidence, efficiency, and overall satisfaction. \textbf{Future work} will focus on enhancing LLM usages \cite{Radhakrishna2026Intune}, personalization, and engagement through predictive booking recommendations, sustainability-aware features (e.g., carbon footprint estimation), AR-based contextual assistance, collaborative group planning, multilingual support, and social/gamified interactions.


\FloatBarrier
\bibliographystyle{IEEEtran}
\bibliography{references}

@inproceedings{ho2022poibert,
  title={{POIBERT: A transformer-based model for the tour recommendation problem}},
  author={Ho, Ngai Lam and Lim, Kwan Hui},
  booktitle={2022 IEEE International Conference on Big Data (Big Data)},
  pages={5925--5933},
  year={2022},
  organization={IEEE}
}

@article{de2024trip,
  title={{TRIP-PAL: Travel planning with guarantees by combining large language models and automated planners}},
  author={de la Rosa, Tomas and others},
  journal={arXiv preprint arXiv:2406.10196},
  year={2024}
}

@article{wang2023plan,
  title={{Plan-and-solve prompting: Improving Zero-shot chain-of-thought reasoning by Large Language Models}},
  author={Wang, Lei and others},
  journal={arXiv preprint arXiv:2305.04091},
  year={2023}
}

@inproceedings{hasan2023sapien,
  title={{SAPIEN: affective virtual agents powered by Large Language Models}},
  author={Hasan, Masum and others},
  booktitle={11th Int. Conf. on Affective Computing and Intelligent Interaction Workshops and Demos},
  pages={1--3},
  year={2023},
  organization={IEEE}
}

@inproceedings{Radhakrishna2026Intune,
  title={{INTUNE System-of-Systems: An Event-Driven Architecture for Incremental Knowledge Distillation in Compact LLMs}},
  author={Bharuka, Radhakrishna and Pawar, Abhang and Dwivedi, Nilesh-Vinod and Guha, Anshuman and Chaturvedi, Animesh},
  booktitle={13th Int. Conf. on Data Science and Advanced Analytics (DSAA)},
  year={2026},
  organization={IEEE}
}

@inproceedings{pati2025evaluating,
  title={{Evaluating the Efficacy of Next. js: A Comparative Analysis with React. js on Performance, SEO, and Global Network Equity}},
  author={Pati, Swostik and Zaki, Yasir},
  booktitle={Companion Proceedings of the ACM on Web Conference 2025},
  pages={1239--1243},
  year={2025}
}

@inproceedings{ahmed2025quality,
  title={{Quality Assurance for LLM-RAG Systems: Empirical Insights from Tourism Application Testing}},
  author={Ahmed, Bestoun S and others},
  booktitle= {IEEE Int. Conf. on Software Testing, Verification and Validation Workshops (ICSTW)},
  pages={200--207},
  year={2025},
  organization={IEEE}
}

@inproceedings{narasayya2022multi,
  title={{Multi-tenant Cloud Data Services: State-of-the-art, challenges and opportunities}},
  author={Narasayya, Vivek and Chaudhuri, Surajit},
  booktitle={International Conference on Management of Data},
  pages={2465--2473},
  year={2022}
}

@article{zheng2014urban,
  title={Urban computing: concepts, methodologies, and applications},
  author={Zheng, Yu and Capra, Licia and Wolfson, Ouri and Yang, Hai},
  journal={ACM Transactions on Intelligent Systems and Technology (TIST)},
  volume={5},
  number={3},
  pages={1--55},
  year={2014},
  publisher={ACM New York, NY, USA}
}

@article{jin2023spatio,
  title={Spatio-temporal graph neural networks for predictive learning in urban computing: A survey},
  author={Jin, Guangyin and Liang, Yuxuan and Fang, Yuchen and Shao, Zezhi and Huang, Jincai and Zhang, Junbo and Zheng, Yu},
  journal={IEEE Transactions on Knowledge and Data Engineering},
  volume={36},
  number={10},
  pages={5388--5408},
  year={2023},
  publisher={IEEE}
}

@article{agarwal2021understanding,
  title={Understanding driver-passenger interactions in vehicular crowdsensing},
  author={Agarwal, Dhruv and others},
  journal={Proceedings of the ACM on Human-Computer Interaction},
  volume={5},
  number={CSCW2},
  pages={1--24},
  year={2021},
  publisher={ACM New York, NY, USA}
}

@article{mansouri2017data,
  title={Data storage management in Cloud environments: Taxonomy, survey, and future directions},
  author={Mansouri, Yaser and Toosi, Adel Nadjaran and Buyya, Rajkumar},
  journal={ACM Computing Surveys (CSUR)},
  volume={50},
  number={6},
  pages={1--51},
  year={2017},
  publisher={ACM New York, NY, USA}
}

\end{document}